\PassOptionsToPackage{cmex10}{amsmath}

\documentclass{article}
\usepackage{arxiv}

\usepackage[utf8]{inputenc}
\usepackage[T1]{fontenc}
\usepackage{microtype}
\usepackage{textcomp}
\usepackage{nicefrac}

\usepackage{amsmath}
\usepackage{amssymb}
\usepackage{amsthm}
\usepackage{eqparbox}

\usepackage{graphicx}
\usepackage{float}
\usepackage{subfig}
\usepackage{adjustbox}
\usepackage{dblfloatfix}
\usepackage{pbalance}

\usepackage{array}
\usepackage{booktabs}
\usepackage{multirow}
\usepackage{makecell}
\usepackage{mdwtab}

\usepackage{algorithm}
\usepackage{algpseudocode}

\algrenewcommand\algorithmicindent{1.2em}

\usepackage{xcolor}
\usepackage{soul}
\usepackage{framed}
\usepackage{pifont}

\providecommand{\cmark}{\ding{51}}
\providecommand{\xmark}{\ding{55}}

\colorlet{shadecolor}{yellow}

\usepackage{natbib}
\setcitestyle{numbers,square,comma}
\usepackage{url}

\usepackage{titlesec}

\titlespacing*{\section}
{0pt}{8pt plus 1pt minus 1pt}{4pt}

\titlespacing*{\subsection}
{0pt}{6pt plus 1pt minus 1pt}{3pt}

\titlespacing*{\subsubsection}
{0pt}{5pt plus 1pt minus 1pt}{2pt}

\titlespacing*{\paragraph}
{0pt}{4pt}{0.5em}

\AtBeginDocument{%
    \setlength{\abovedisplayskip}{5pt}
    \setlength{\belowdisplayskip}{5pt}
    \setlength{\abovedisplayshortskip}{3pt}
    \setlength{\belowdisplayshortskip}{3pt}
}

\usepackage{hyperref}
\usepackage{doi}

\hypersetup{
    hidelinks,
    pdftitle={Beyond Dataset Boundaries: Attention-Guided
    Brain Tumor Analysis with Nature-Inspired Fuzzy
    Optimization and Anatomical Feature Fusion},
    pdfsubject={Brain Tumor Segmentation and Classification},
    pdfauthor={Pranshu Jena, Umesh C. Pati, Pankaj Kumar Sa},
    pdfkeywords={Adam Leopard Hunting Optimization,
    Brain Tumor Classification,
    Fuzzy Classification Layer,
    Handcrafted Feature Fusion,
    Cross-Dataset Generalization}
}

\title{Beyond Dataset Boundaries: Attention-Guided Brain Tumor Analysis with Nature-Inspired Fuzzy Optimization and Anatomical Feature Fusion}

\author{
\begin{minipage}[t]{0.32\textwidth}
\centering
\href{https://orcid.org/0009-0007-1518-8973}
{\includegraphics[height=0.9em]{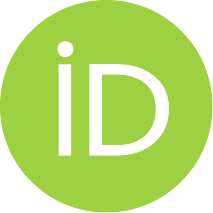}\hspace{1mm}\textbf{Pranshu Jena}}\\
Department of ECE\\
National Institute of Technology Rourkela\\
India\\
\texttt{\scriptsize pranshujena16@gmail.com}
\end{minipage}
\hfill
\begin{minipage}[t]{0.32\textwidth}
\centering
\href{https://orcid.org/0000-0001-9805-2543}
{\includegraphics[height=0.9em]{orcid.pdf}\hspace{1mm}\textbf{Umesh C. Pati}}\\
Department of ECE\\
National Institute of Technology Rourkela\\
India\\
\texttt{\scriptsize ucpati@nitrkl.ac.in}
\end{minipage}
\hfill
\begin{minipage}[t]{0.32\textwidth}
\centering
\href{https://orcid.org/0000-0002-8362-3873}
{\includegraphics[height=0.9em]{orcid.pdf}\hspace{1mm}\textbf{Pankaj Kumar Sa}}\\
Department of CSE\\
National Institute of Technology Rourkela\\
India\\
\texttt{\scriptsize pankajksa@nitrkl.ac.in}
\end{minipage}
}

\renewcommand{\shorttitle}{Attention-Guided Nature-Inspired Anatomical-Based Brain Tumor Diagnosis}

\hypersetup{
pdftitle={A template for the arxiv style},
pdfsubject={q-bio.NC, q-bio.QM},
pdfauthor={Pranshu~Jena,  Umesh~C.~Pati, Pankaj~Kumar~Sa,},
pdfkeywords={First keyword, Second keyword, More},
}

\begin{document}
\maketitle

\begin{abstract}
	The two-stage segmentation and classification frameworks often yield crisp-boundary predictions that limit the ability of CNNs to address inter-class similarity and intra-class variability, as well as morphological feature-based tumor-class overlap, in brain tumor MRI. This remains susceptible to majority-class bias and dataset-specific overfitting, which collectively undermine its generalizability in clinically heterogeneous scenarios. To address this gap, our work proposes a morphologically fused Hand-Crafted (HC) deep feature classification task using a rule-based Fuzzy Classification Layer (FCL) and a nature-inspired Adam Leopard Hunting Optimization (ALHO) mechanism. An attentive segmentation-guided tumor RoI expansion strategy facilitates this framework, which is trained, evaluated, and tested, emphasizing cross-dataset-based generalization performance to overcome the poor generalizability of traditional two-stage frameworks, which lead to high failure rates. The proposed two-stage framework achieves an overall accuracy of 97.82\%, improving on the baseline model by 2.33\%. The inclusion of the HC block reduces the number of misclassified samples by 14, 59, and 10 on Figshare (Whole MRI), Sartaj, and Figshare (Segmented), respectively, compared to traditional deep feature extraction. These results demonstrate the feasibility of the two-stage framework for effectively addressing inter-class and intra-class issue, as well as bias towards the majority class.
\end{abstract}


\section{Introduction}
\label{sec:introduction}
Brain tumors are abnormal growths of cells within the intracranial region of the brain. These are often associated with high mortality because of their location, rapid progression in aggressive forms, and potential damage to vital neurological functions \cite{jbhi1}. The detection of brain tumors is becoming increasingly challenging due to their indistinct boundaries, invasive behavior, and therapy-resistant tumor stem cells \cite{jbhi2}. In 2016, the World Health Organization (WHO) classification of tumors incorporated molecular biomarkers alongside histopathological features to define tumor types and categories \cite{tmi5}. However, the invasive mechanisms are complex and remain a significant challenge in clinical neuro-oncology. Despite the current treatment protocol, the recurrence of brain tumors in the majority of cases is inevitable, resulting in limited patient survival. 

Nowadays, computer-assisted analysis of Brain Tumor Scans (BTS) has emerged as a crucial tool in non-invasive neuro-oncological imaging, which assists in the segmentation and classification of intracranial tumors \cite{jbhi3}. These analyses provide quantitative information on tumor size, shape, intensity, and morphology. This provides potential support for differentiating tumor subtypes, assessing tumor progression, estimating recurrence risk, and evaluating overall survival \cite{jbhi4}. However, existing approaches continue to exhibit limitations in handling the substantial intraclass heterogeneity and inter-class similarity in BTS \cite{jbhi1}. Anatomical variability, irregular tumor boundaries, heterogeneous tissue intensity, and differences in tumor features can cause a conventional CNN to learn anatomically biased features. As a result, models may perform well on visually distinct cases but exhibit reduced robustness to tumors with subtle anatomical features. These limitations highlight the need for a robust framework to address tumor segmentation in the first stage while preserving the spatial and anatomical features of the tumor region. In the second-stage classification, the discriminative pathological features of the tumor classes are learned without background features. Therefore, integrating anatomically informed tumor segmentation and subsequent classification provides a clinically crucial approach for addressing the challenges of high intra-class variability and low inter-class separability in brain scans.

Existing stage-wise frameworks treat tumor localization, optimization, and decision-making as isolated processes, and their performance strongly depends on how the training and validation sets are structured. To understand these research gaps in a stage-wise manner, a comprehensive
analysis of the proposed framework is conducted in this work. A stage-based framework that integrates semantic segmentation with rule-based fuzzy classification, together with an improved optimization strategy, is designed to enhance data-driven feature analysis. In the first stage, the tumor region
is segmented and extracted from the entire BTS and is expanded by 5 pixels to retain the boundary context. In the second stage, the expanded region is classified by a rule-based approach. The main contributions of this work are summarized as follows:

\begin{itemize}

    \item We employ an attention mechanism to perform semantic segmentation and extraction of the tumor region from the entire BTS.
    
    \item We propose a rule-based classification approach combined with a nature-inspired
    optimization approach. This enables the effective extraction of spatial tumor features, thereby enhancing classification performance.
    
    \item An extensive performance analysis is carried out to explain the generalization failure of existing methods across the BTS. This provides new insights into the fundamental limitations of current approaches and guidance for proposed framework development.   

    \item Extensive simulation is performed on three publicly available datasets with distinct tumor characteristics for both diagnostic and prognostic tasks. This demonstrates the strong generalization of the proposed framework and highlights its potential for broad applicability in real-world clinical scenarios.
\end{itemize}

The remainder of this paper is organized as follows: Section \ref{rw} provides a detailed analysis of the existing literature on deep learning-based brain tumor segmentation and classification. The research gaps that motivate the present work are also identified there. The Section \ref{dataset} presents the dataset distribution and its anatomical feature per-class details. Section \ref{overview} describes the proposed framework that covers the overall system architecture. Section \ref{result} presents the experimental setup as well as reports and discusses the results. Finally, Section \ref{conclusion} concludes the paper and outlines directions for future research.

\section{Literature Review} \label{rw}

Brain tumor diagnosis from MRI involves two factors: segmentation, which localizes the tumor, and classification, which assigns its type. 
Swati et al. \cite{swati2019brain} fine-tuned a pre-trained VGG19 block-wise on the Figshare CE-MRI dataset and obtained 94.82\% accuracy under patient-wise five-fold cross-validation. However, the whole slice was processed by a network of about 144 million parameters. Gumaei et al. \cite{gumaei2019hybrid} classified PCA-reduced normalized GIST features with a regularized extreme learning machine and obtained an accuracy of 92.61\% across five-fold. However, in both studies, the tumor was not localized before classification.

This was addressed in Agrawal et al. \cite{AGRAWAL2022199} combined 3-D U-Net segmentation on BraTS 2020 with CNN classification on a four-class Kaggle dataset with an accuracy of 90\%. However, the two stages were trained on separate datasets, and the segmented regions were not utilized for classification. Furthermore, the reported glioma recall was only 0.04, while the Dice score of 1.28 exceeded its theoretical upper bound of 1.0, raising concerns regarding the consistency and reliability of the reported results. In \cite{divya2022building}, the proposed model showed that preprocessing affected whole-image classification: DenseNet169 reached 93.29\% accuracy with histogram equalization but 86.90\% with logarithmic transformation. However, the enhancement was applied globally, and only 472 slices with coarse benign, malignant and normal labels were used. Both studies depended on fully annotated data. Xiao et al. \cite{xiao2023contrastive} reduced the annotation requirement through self-supervised contrastive learning with dynamic weighting and jigsaw augmentation, obtaining 93.89\%, 91.68\% and 91.77\% accuracy on the Kaggle, Figshare and a private metastasis dataset, respectively. However, 800 pre-training epochs were required, the accuracy remained below the supervised ResNet-18 baseline, i.e., 94.33\%. Anatomical-based glioma–meningioma confusion persisted, and the tumor was localized only implicitly.

Iriawan et al. \cite{iriawan2024yolo} localized the tumor with YOLOv3/v4 before U-Net segmentation and obtained a correct classification ratio of 97.85\%. However, the tight bounding box deprived the U-Net of the contrasting surrounding tissue, so that YOLOv4-UNet failed on noisy images. Moreover, the tumor type was not classified, and only 14 test images were used. Tehsin et al. \cite{tehsin2024dasam} added type classification via disease and spatial attention (DaSAM), achieving an overall accuracy of 96\%. However, the attention maps occasionally covered too small or additional areas, and the accuracy decreased to 85\% in cross-dataset testing. Yuan \cite{yuan2024brain} replaced implicit attention with explicit Mask R-CNN masks using channel and spatial attention on BraTS 2020 that obtained a Dice of range 0.931–0.959. However, all tumors were treated as one category. Akter et al. \cite{akter2024brain} introduced interpretability through first- and second-order statistical features, seven machine learning classifiers, and LIME, reporting 100\% accuracy for six classifiers on Figshare. However, the features were computed over the whole slice, and the absence of external validation raised a concern of overfitting. Avazov et al. \cite{avazov2024dynamic} reduced the segmentation cost with a lightweight spatial-attention U-Net with a DSC of 0.93 on Figshare. However, low-contrast edges and small tumors were mis-segmented leading to high failure cases and no classification was performed, and only a single modality was used. The high failure rate due to mis-segmentation is further addressed in MSegNet \cite{wang2025msegnet}, which fused four MRI sequences using transformer-based cross-modal attention and achieved WT/TC/ET overall Dice scores of 74.34\% on the BraTS 2019 dataset. 

Further gaps still remained to be addressed in the existing framework that includes segmentation in \cite{iriawan2024yolo}, \cite{yuan2024brain}, \cite{avazov2024dynamic}, and \cite{wang2025msegnet} as well as classification \cite{swati2019brain}, \cite{gumaei2019hybrid}, \cite{divya2022building}, \cite{xiao2023contrastive}, \cite{tehsin2024dasam}, and \cite{akter2024brain} were developed separately. 
In \cite{AGRAWAL2022199} the segmented region was not passed to the classifier. The peritumoral context was either removed by tight cropping in \cite{iriawan2024yolo} or diluted by whole-slice processing in \cite{swati2019brain}, \cite{gumaei2019hybrid}, \cite{divya2022building}, \cite{xiao2023contrastive}, \cite{tehsin2024dasam}, and \cite{akter2024brain}. In consideration, of handcrafted features were not included in \cite{gumaei2019hybrid}, \cite{akter2024brain} and were not fused with deep features of the tumor region.  All classifiers produced crisp decisions, although glioma–meningioma confusion recurred in \cite{swati2019brain, xiao2023contrastive} and \cite{tehsin2024dasam}. Therefore, these issues are addressed in this proposed two-stage framework where a lightweight ShuffleUNet segments the tumor. The segmented region is expanded by a 5 $\times$ 5-pixel margin to retain the tumor boundary and the adjacent peritumoral tissue region. The expanded ROI alone is classified by fusing handcrafted anatomical tumor features with deep features through a fuzzy classification layer that assigns graded class memberships \cite{iriawan2024yolo} and \cite{divya2022building}.

\section{Dataset} \label{dataset}
Numerous publicly available MRI-based brain tumor datasets have emerged to support the development and evaluation of segmentation and classification frameworks. These include the Figshare dataset (comprising three classes: pituitary, glioma, and meningioma) ~\cite{figshare}, the Br35H dataset (comprising two classes: tumor and non-tumor) ~\cite{br35h}, and the Sartaj dataset (comprising four classes: three tumor subtypes and a non-tumor class) ~\cite{sartaj}.

\subsection {Two-Stage Framework Sample Distribution Strategy}

The publicly available dataset distribution is adopted for the proposed two-stage segmentation and classification tasks, as shown in Table~\ref{tab:dataset_split}. The datasets are partitioned to support model training, validation, and testing. The cross-dataset testing is incorporated to assess generalization across distinct data sources. The segmented tumor regions are refined, followed by a 5$\times$5-pixel expansion around the detected tumor boundaries to incorporate the non-tumor region. This expansion strategy preserves the morphological and spatial features of tumor as well as non-tumor regions. The expansion strategy enables the framework to learn the inter-region discriminative feature-map relationship between tumor and non-tumor regions \cite{expansion}.

\subsection{Augmentation Dependency Reduction for Minority-Class Mitigation}
In the classification stage, 100\% of the available non-tumor samples from the Sartaj dataset, representing the minority class, are utilized as mentioned in Table \ref{tab:dataset_split}. Subsequently, an equal number of samples of the generated RoI has been selected from the Figshare Dataset \cite{figshare}. This minority-emphasis balancing strategy reduces bias towards the majority class and limits the risk of overfitting. Furthermore, the non-tumor samples included in the Sartaj dataset introduce variation in feature map extraction.
This strategy excludes reliance on extensive augmentation to overcome transformation-induced excessive similarity among synthetic samples, thereby affecting the training process \cite{Xue_2021}.
\subsection{Training Setup for Two-Stage Framework}
The segmentation task is trained and evaluated using a learning rate of $10^{-4}$, 150 epochs (early stopped at 95 epochs with patience: 15), and the Adam optimizer. The classification framework used a learning rate of $10^{-5}$, and 100 epochs (early-stopped at 70 epochs with patience of 10). The classification task used the proposed optimizer. The entire framework is trained using 10-fold cross-validation.

\subsection{Tumor-Specific Morphological Characteristics}
The dataset consists of four major types of BTS, i.e., Meningioma, Glioma, Pituitary, and No-Tumor, that carry its distinct anatomical tumor characteristics as mentioned below:

\begin{itemize} 

\item Area features highlight the spatial distribution between different tumor classes. Pituitary glands have small, compact regions; meningiomas have larger regions; whereas gliomas have a diffuse, irregular, and infiltrative pattern. No tumor cases typically exhibit symmetric anatomy.

\item Edge strength quantifies the boundary sharpness and structural definition of tumor regions, which depends on the sharpness. This feature reduces misclassification by reducing confusion between compact and infiltrative tumor types in cases of complex boundaries. Meningioma has sharp edges; pituitary has medium-low edges, depending on its severity; and glioma has diffuse, weak boundaries.

\item Sharpness demonstrates the clarity and structural property of the tumor region, where the higher the sharpness, the better defined the boundaries. Meningioma tumors are more sharply defined due to well-defined tumor boundaries. The pituitary demonstrates medium to low sharpness, and the glioma has low sharpness.

\end{itemize}


\begin{table}[!ht]
\centering
\caption{Dataset distribution across segmentation and classification.}
\label{tab:dataset_split}
\renewcommand{\arraystretch}{1.05}
\setlength{\tabcolsep}{2.5pt}
\small
\begin{tabular}{@{}lllc@{}}
\toprule
\textbf{Stage} & \textbf{Dataset / Classes} & \textbf{Purpose} & \textbf{Samples} \\
\midrule
\multirow{5}{*}{Seg.}
& BR35H (Non-tumor) & Train & 100\% (3000) \\
& Figshare & Train & 2452 (80\% of 3064) \\
& Figshare & Val. & 246 (10\% of 2452) \\
& Figshare & Test & 366 (remaining) \\
& Sartaj & Cross-test & 3264 \\
\midrule
\multirow{3}{*}{Cls.}
& Segmented ROIs (5$\times$5 px) & Train & 2452 (80\%) \\
& Figshare (Pit., Gli., Men.) & Balanced & 317/class \\
& Sartaj (Non-tumor) & Balanced & 317 \\
\bottomrule
\multicolumn{4}{@{}l@{}}{\footnotesize Pit.: pituitary; Gli.: glioma; Men.: meningioma.}
\end{tabular}
\end{table}

\begin{algorithm}[]
\caption{Proposed ShuffleUNet-Based Segmentation and 
ALHO-Optimized Hybrid Brain Tumor Classification}
\label{alg:proposed_framework}

\small
\begin{algorithmic}[1]
\Require Input brain MRI image $I$
\Ensure Predicted tumor class $\hat{y}$

\Statex \textbf{Stage 1: Tumor Segmentation and ROI Refinement}

\State Preprocess input MRI image $I$
\State Obtain tumor segmentation mask $M=\operatorname{ShuffleUNet}(I)$
\State Expand tumor ROI using a $5\times5$ neighborhood: $M_{ROI}=\operatorname{Expand}(M,K_{5\times5})$
\State Extract refined tumor region $I_{ROI}=I\odot M_{ROI}$

\Statex \textbf{Stage 2: Hybrid Feature Extraction, Feature fusion and ALHO-Optimized Classification }

\State Extract deep features using fine-tuned ResNet50: $F_D=\operatorname{ResNet50}_{FT}(I_{ROI})$
\State Extract handcrafted features $F_H=[A,E,S]$ (area, edge strength, and sharpness)
\State Evaluate feature relevance using information gain and entropy
\State Retain informative handcrafted features: $F_H^{*}=\operatorname{Select}_{IG,Ent}(F_H)$
\State Normalize and concatenate features: $F=\operatorname{Concat}(F_D,F_H^{*})$

\Statex \textbf{ALHO-Optimized Classification}

\State Initialize classifier parameters $\theta_0$, momentum $m_0$, velocity $v_0$, and ALHO parameters $\lambda_0,tRad_0$
\State Initialize best solution $\theta^*$ and best loss $L^*$
\For{$t=1$ to $T$}
    \State Compute classification loss $L_t=\mathcal{L}_{cls}(f(F;\theta_t),y)$
    \State Compute gradient $g_t=\nabla_{\theta}L_t$
    \State Update momentum $m_t=\beta_{1,t}m_{t-1}+(1-\beta_{1,t})g_t$
    \State Update velocity $v_t=\beta_2v_{t-1}+(1-\beta_2)g_t^2$
    \State Apply bias correction: $\hat m_t=m_t/(1-\beta_{1,t}^{t})$, $\hat v_t=v_t/(1-\beta_2^t)$
    \State Update adaptive learning rate $a_t=a/(1+0.001t+|g_t|)$
    \State Update exploration factor $\lambda_t=\max(0.01,\lambda_0(0.999)^t)$ and trust radius $r_t=\max(0.01,tRad_0(0.99)^t)$
    \State Generate Lévy-flight exploration $L_t=\lambda_t\operatorname{sign}(X)|U|^{-1.5}$
    \State Generate exploitation term $E_t=a(\theta^*-\theta_t)\cos(\pi X)$
    \State Compute hybrid update direction $\Delta_t=\hat m_t/(\sqrt{\hat v_t}+\epsilon)+L_t+E_t$
    \State Apply trust-region constraint $\Delta_t=\operatorname{clip}(\Delta_t,-2r_t,2r_t)$
    \State Update classifier parameters $\theta_{t+1}=\theta_t-a_t\Delta_t$
    \If{$L(\theta_t)<L^*$}
        \State $\theta^* \gets \theta_t$
        \State $L^* \gets L(\theta_t)$
    \EndIf
\EndFor

\Statex \textbf{Final Classification}

\State Optimize classifier using best parameters $\theta^*$
\State Predict tumor category $\hat y=\arg\max_{c\in\{1,2,3,4\}}P(c\mid F;\theta^*)$
\State \Return Predicted tumor class $\hat y$

\end{algorithmic}
\end{algorithm}

\begin{figure*}[!h]
    \centering
    \includegraphics[width = 1\textwidth]{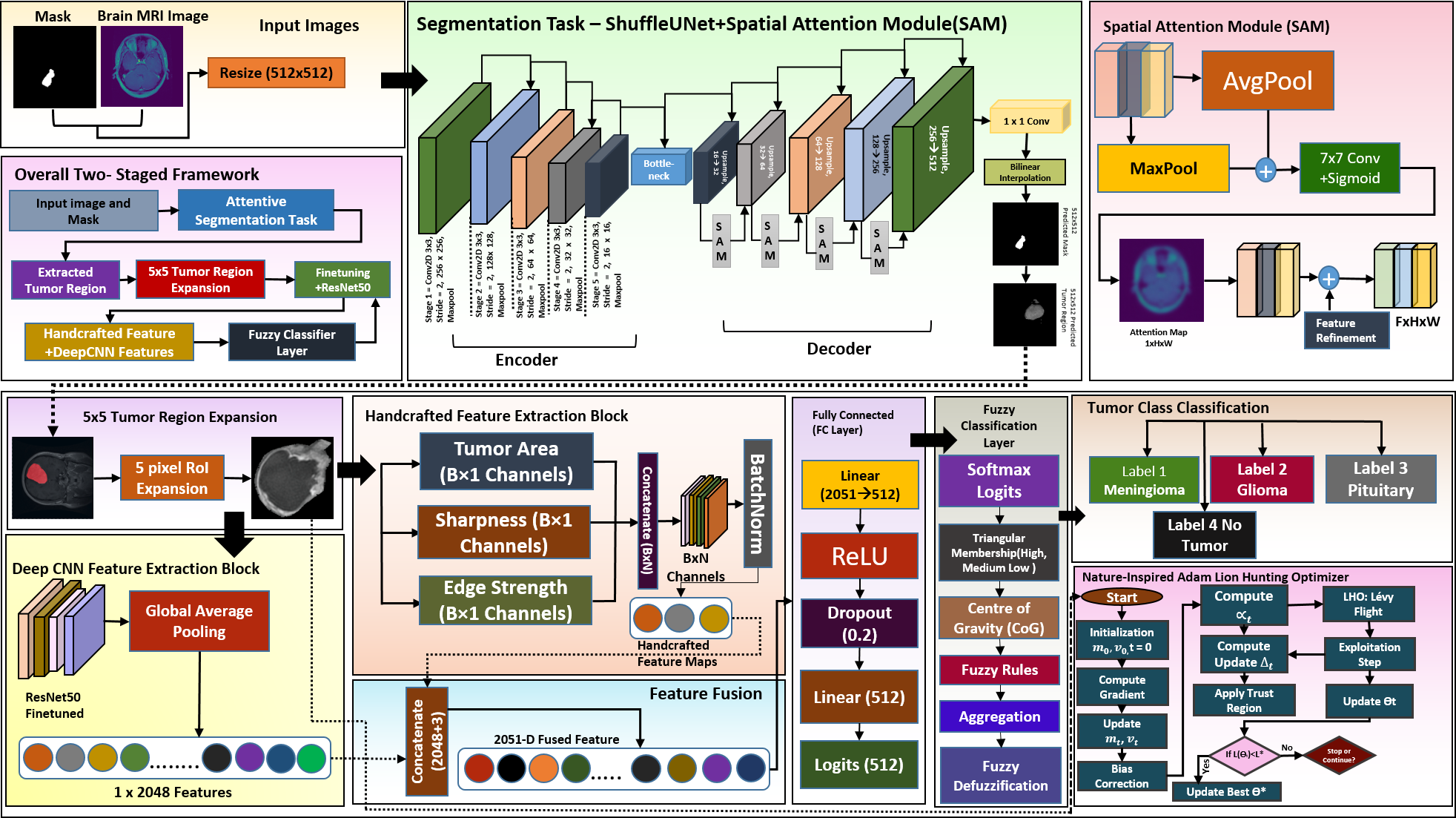}
    \caption{Proposed Two-Stage Brain Tumor  Framework}
    \label{fig:two-stage-framework}
\end{figure*}

\section{Overview of Proposed Two-Stage Framework} \label{overview}
Our entire framework can be summarized in four key stages: Step 1 involves attentive tumor segmentation using the pretrained ShuffleNetv2$\times$1 as the U-Net encoder, integrated with the SAM for precise pixel-wise tumor localization. Step 2 focuses on extracting the segmented tumor region, followed by 5$\times$5-pixel expansion and the generation of the three selected handcrafted feature descriptors, namely area, edge strength, and sharpness. Step 3 performs rule-based brain tumor classification using fused deep CNN representations and handcrafted morphological features through a Fuzzy Classification Layer (FCL). Finally, Step 4 involves model optimization and backpropagation using the nature-inspired Adaptive Leopard Hunting Optimizer (ALHO) for enhanced convergence and classification performance. The overall framework as shown in Fig. ~\ref{fig:two-stage-framework}.

\subsection{Segmentation Task}
The segmentation task utilizes a U-Net architecture along with ShuffleNetV2$\times$1 as the encoder and a Spatial Attention Module (SAM) as an attention module at each level of decoder.
The ShuffleNetV2$\times$1 encoder, integrated with the SAM, is employed within the U-Net framework for segmenting the tumor region from BTS ~\cite{zhang2025measegnet}. The encoder extracts hierarchical feature representations from the MRI images through convolutional operations and progressive downsampling. At each encoder stage, the extracted feature maps are provided to the SAM to enhance tumor-relevant spatial regions. The deepest encoder feature representation is forwarded to the bottleneck layer and subsequently passed through the decoder pathway, where the feature maps are progressively up-sampled by a factor of 2. At each decoder stage, the up-sampled decoder features are concatenated with the corresponding encoder feature maps, which have been refined through SAM, and both have the same spatial dimensions. The fused feature maps are further processed through convolutional layers to generate the final binary tumor segmentation mask. The model performs attentive pixel-wise classification by assigning each pixel to either the tumor or background class (1: Tumor Pixel and 0: Normal Pixel) based on learned spatial and contextual representations. The predicted segmentation mask is subsequently compared with the corresponding ground truth mask to evaluate segmentation performance as shown in Figure \ref{fig:two-stage-framework}. The entire logic of the segmentation task is presented in Algorithm \ref{alg:proposed_framework}.


\subsection{Classification Task}
The classification task combines the discriminative feature map from a fine-tuned ResNet-50 \cite{resnet} backbone along with anatomical as well as morphological tumor features in the proposed handcrafted block. This also includes rule-based fuzzy classification at the final prediction level. The entire task is optimized using the proposed nature-inspired optimizer.

\subsubsection{Nature-Inspired Adam Leopard Hunting Optimizer (ALHO)}
ALHO is a modified Adam optimizer that efficiently uses the Leopard Hunting Optimization (LHO) technique. This modified optimizer is designed to reduce the tendency to converge to suboptimal local minima. This thereby reduces misclassification rates when the anatomical properties of tumor classes are complex, unlike conventional optimizers. The LHO technique is a nature-inspired approach that combines L\'evy-Flight optimization with trust-region methods to enhance the performance of the Adam optimizer ~\cite{levy}. This technique follows a similar pattern to leopard hunting, in which it pursues its prey. ALHO integrates exploration-aware search, historical solution guidance, and trust-region stabilization to improve convergence robustness, thereby promoting smoother, more discriminative decision boundaries. 
\begin{table}[!th]
    \centering
    \caption{Comparison between Adam and the Proposed Innovative ALHO}
    \renewcommand{\arraystretch}{1.0} 
    \setlength{\tabcolsep}{12pt}       
    \label{tab:adamlho}
    \begin{tabular}{lcc}
        \toprule
        \textbf{Feature} & \textbf{Adam} & \textbf{ALHO} \\
        \midrule
        Adaptive Learning Rate & \checkmark & \checkmark \\
        Momentum Correction & \checkmark & \checkmark \\
        Second Moment Estimate & \checkmark & \checkmark \\
        Bias Correction & \checkmark & \checkmark \\
        Lévy Flight Exploration & \xmark & \checkmark \\
        Trust Region Constraint & \xmark & \checkmark \\
        Adaptive Exploration Decay & \xmark & \checkmark \\
        Best Solution Exploitation & \xmark & \checkmark \\
        Dynamic Momentum Adaptation & \xmark & \checkmark \\
        \bottomrule
    \end{tabular}
    
\end{table}


The Leopard Hunting Mechanism mimics the hunting strategy similar to the leopard in a specific region. This strategy follows L\`evy Flight optimization ~\cite{kamaruzaman2013levy} including the trust-region mechanism ~\cite{yuan2000review}. This method defines a trusted neighborhood region around the current solution. The l\'evy flight optimization algorithm uses heavy-tailed behavior to balance the step size. The detailed workflow of the proposed innovative ALHO optimizer is shown in Fig. ~\ref{fig:two-stage-framework}. The Adam optimizer can plateau in poor local minima regions. The LHO optimization technique introduces Levy heuristic optimization, a hybrid search strategy (local + global), a global search, and a trust region, which are used to optimize the classification stage, as shown in Algorithm \ref{alg:proposed_framework}. The development of ALHO and its factors, integrated with Adam, are presented in Table \ref{tab:adamlho}.

\subsection{Rule-Based Morphological Feature Classification Network}
The Rule-Based Morphological Feature Classification Network performs uncertainty-aware brain tumor classification using fused deep semantic and handcrafted structural representations. This network consists of two major components, namely the handcrafted morphological feature extraction module and the rule-based fuzzy classification layer ~\cite{fuzzy}.

\subsubsection{Handcrafted Morphological Feature Extraction Block (HC Block)}
The handcrafted feature extraction module constitutes a crucial component of the proposed hybrid classification framework, extracting explicit morphological and structural descriptors from the tumor regions to complement the deep semantic representations learned by the ResNet50 backbone. The handcrafted feature block independently computes multiple morphological descriptors, namely area, edge strength, and sharpness, from the MRI images and expanded ROI tumor regions. As shown in Fig.~\ref{fig:two-stage-framework}.



The handcrafted features are normalized using a logarithmic transformation and statistical normalization. The normalized features are further concatenated with the deep semantic feature maps extracted from the ResNet50 backbone to generate the final fused anatomically guided feature vector. This fusion mechanism enables the classifier to jointly learn high-level visual representations and explicit structural tumor characteristics. The fused features provide anatomical information on tumor shape, boundary characteristics, and tumor area, thereby improving inter-class variability among visually overlapping tumor categories, such as Pituitary, Meningioma, Glioma, and No Tumor.  Subsequently, it enhances classification robustness and reduces misclassification among borderline tumor cases. 

\subsubsection{Rule-Based Fuzzy Classification Layer (FCL)}
The fuzzy classification layer constitutes the final decision-making component of the proposed two-stage framework, where uncertainty-aware tumor classification is performed using a fuzzy inference system ~\cite{fuzzyclassification}. The fuzzy layer operates on the probabilistic logits produced by the fused CNN–handcrafted-feature classifier, refining the final prediction through fuzzy membership modeling and centroid-based reasoning. Let $P$ denote the softmax probability vector obtained from the classifier output. Each probability value is independently fuzzified using triangular membership functions corresponding to low, medium, and high confidence levels. The fuzzy membership representations are expressed \cite{pedrycz1994triangular} in:

\begin{equation}
\begin{aligned}
\mu_{low}  &= Trimf(P,[0,0,0.5]) \\
\mu_{med}  &= Trimf(P,[0.25,0.5,0.75]) \\
\mu_{high} &= Trimf(P,[0.5,1,1])
\end{aligned}
\end{equation}

where $\mu_{low}$, $\mu_{med}$, and $\mu_{high}$ denote the fuzzy membership activations corresponding to low, medium, and high confidence regions, respectively.

The triangular membership functions enable smooth transitions in confidence and uncertainty modeling across overlapping tumor classes. The low membership function captures weak classifier confidence, whereas the medium and high membership functions model moderate and strong confidence regions, respectively ~\cite{app13158927}. Following fuzzification, a rule-based inference mechanism is employed to model tumor-specific decision behavior. The fuzzy rules combine CNN confidence scores with handcrafted structural features, such as area, edge strength, and sharpness, to refine the classification process. The fuzzy rules followed in \cite{watts2014meningioma, claes2007diffuse, jaursch2021pituitary, chaudhary2011pituitary} has been formulated as:
\begin{equation}
\small
\begin{aligned}
R_1 &: \ IF \ Area \ is \ LOW, \ EdgeStrength \ is \ MODERATE\text{-} \\
    & \ \  \ \ HIGH, Sharpness \ is \ MODERATE \\
    & \ THEN \ Pituitary \ Confidence \ is \ HIGH
\\[3pt]
R_2 &: \ IF \ Area \ is \ HIGH, \ EdgeStrength \ is \ HIGH, \\
    & \ \ \ \ Sharpness \ is \ HIGH \\
    & \ THEN \ Meningioma \ Confidence \ is \ HIGH
\\[3pt]
R_3 &: \ IF \ Area \ is \ HIGH, \ EdgeStrength \ is \ LOW, \\
    & \ \ \ \ Sharpness \ is \ LOW \\
    & \ THEN \ Glioma \ Confidence \ is \ HIGH
\end{aligned}
\end{equation}
The activated fuzzy rules are aggregated to generate the final fuzzy output representation. Subsequently, COG-based defuzzification is applied to convert the aggregated fuzzy representation into a crisp confidence score for each tumor class. The centroid defuzzification process \cite{lee1990fuzzy} is represented as:

\begin{equation}
COG = \frac{\int \mu(x)x \, dx}{\int \mu(x) \, dx}
\end{equation}

where $\mu(x)$ denotes the aggregated fuzzy membership response and $x$ represents the fuzzy universe of discourse.

The centroid-based defuzzification computes the center of the aggregated fuzzy distribution, thereby yielding a stable, intra-aware class confidence representation. Finally, the tumor class corresponding to the maximum defuzzified confidence score is selected as the final prediction. The rule-based FCL layer significantly improves robustness in borderline and visually overlapping tumor cases. This is achieved by introducing smooth decision boundaries and uncertainty-aware reasoning into the classification framework, as shown in Fig. \ref{fig:two-stage-framework}.

\section{Results} \label{result}
The proposed two-stage framework is evaluated under identical training data and experimental conditions across three publicly available MRI brain tumor datasets: Figshare (Whole MRI Scan), Sartaj, and Figshare (Segmented). This is conducted to evaluate the effect of attentive segmentation, the ALHO optimizer, and enhanced performance due to the HC  block incorporated in the classification task.

\subsection{Handcrafted Feature Selection via Information-Theoretic Evaluation}
The HC block uses anatomically based morphological features to capture tumor-specific structural characteristics, i.e., area, sharpness, edge-strength, contrast, texture, symmetry, noise, and heterogeneity. These anatomically based morphological features are evaluated across three complementary criteria: feature importance, information gain, and entropy, as shown in Table~\ref{tab:feature_importance}. This analysis provides the relative contribution of class uncertainty and the anatomy of tumor classes crucial for the classification task. This indicates that lower entropy reflects higher discriminative certainty, and vice versa. This evaluation includes the best three anatomically based feature descriptors incorporated in the HC block. The HC block is further utilized to overcome the inclusion of  redundant or low-certainty features that could reduce inter-class separability. Hence, based on this analysis, the top three anatomical-based feature descriptors are area, sharpness, and edge strength, with an importance of 0.2949, an information gain of 0.1126, and an entropy of 0.4959 for area. Subsequently, sharpness provides an importance of 0.1499, an information gain of 0.0496, and an entropy of 0.5588, and edge strength provides an importance of  0.1256, an information gain of 0.0840, and an entropy of 0.5245. These are further selected for fusion with the deep semantic feature maps extracted by the ResNet-50 backbone. These three anatomical descriptors provide the highest discriminative certainty and the most significant reduction in inter-class ambiguity.


\begin{table}[h]
\centering
\caption{Performance Evaluation of HC and ResNet-50 Features With the Best-Performing Values Highlighted}
\label{tab:feature_importance}

\scriptsize
\setlength{\tabcolsep}{2.5pt} 
\renewcommand{\arraystretch}{1.05} 

\begin{tabular}{l c c c c}
\toprule
\textbf{HC Features} & \textbf{Importance} & \textbf{Information Gain} & \textbf{Entropy}  \\
\midrule

Area         & \textbf{0.2949} & \textbf{0.1126} & \textbf{0.4959} \\
Sharpness    & \textbf{0.1499} & \textbf{0.0496} & \textbf{0.5588} \\
Edge Strength& \textbf{0.1256} & \textbf{0.0840} & \textbf{0.5245} \\
Contrast     & 0.1121          & 0.0141          & 0.5943         \\
Texture      & 0.1089          & 0.0027          & 0.6058           \\
Symmetry     & 0.0799          & 0.0185          & 0.5899           \\
Noise        & 0.0729          & 0.0028          & 0.5609           \\
Heterogeneity& 0.0556          & 0.0475          & 0.5799           \\

\bottomrule
\end{tabular}

\noindent\parbox{\linewidth}{%
\raggedright\footnotesize
Higher Feature Importance and Information Gain indicate better performance, 
while lower Entropy indicates higher certainty. Bold values denote 
top-performing features.}
\end{table}

\subsection{Comparision of ALHO across Conventional Optimizers}

Table~\ref{tab:combined_results} presents an optimizer-wise performance comparison under identical training conditions, i.e.,  a learning rate of $10^{-5}$, 100 epochs with early stopping(patience: 10), and 10-fold cross-validation with all the architectural components utilized in the classification task. 


\begin{table*}[!t]
\centering
\scriptsize
\renewcommand{\arraystretch}{1.1}
\setlength{\tabcolsep}{3pt}
\caption{Optimizer-wise Performance Comparison across Different Datasets}
\label{tab:combined_results}

\resizebox{\textwidth}{!}{%
\begin{tabular}{lcccccc|cccccc|cccccc}
\toprule

\multirow{2}{*}{\textbf{Optimizer}}
& \multicolumn{6}{c}{\textbf{Figshare (Whole MRI Scan)}}
& \multicolumn{6}{c}{\textbf{Sartaj}}
& \multicolumn{6}{c}{\textbf{Figshare (Segmented)}} \\

\cmidrule(lr){2-7}
\cmidrule(lr){8-13}
\cmidrule(lr){14-19}

& \textbf{Acc}$\scriptstyle\uparrow$
& \textbf{MCC}$\scriptstyle\uparrow$
& \textbf{AUC}$\scriptstyle\uparrow$
& \textbf{Prec}$\scriptstyle\uparrow$
& \textbf{TPR}$\scriptstyle\uparrow$
& \textbf{F1}$\scriptstyle\uparrow$

& \textbf{Acc}$\scriptstyle\uparrow$
& \textbf{MCC}$\scriptstyle\uparrow$
& \textbf{AUC}$\scriptstyle\uparrow$
& \textbf{Prec}$\scriptstyle\uparrow$
& \textbf{TPR}$\scriptstyle\uparrow$
& \textbf{F1}$\scriptstyle\uparrow$

& \textbf{Acc}$\scriptstyle\uparrow$
& \textbf{MCC}$\scriptstyle\uparrow$
& \textbf{AUC}$\scriptstyle\uparrow$
& \textbf{Prec}$\scriptstyle\uparrow$
& \textbf{TPR}$\scriptstyle\uparrow$
& \textbf{F1}$\scriptstyle\uparrow$ \\

\midrule

SGD(M)
& 76.87 & 63.37 & 93.25 & 73.57 & 65.98 & 73.59
& 88.01 & 76.11 & 96.58 & 85.98 & 91.56 & 88.68
& 72.01 & 41.02 & 85.01 & 74.10 & 71.02 & 72.40 \\

RMSProp
& 91.21 & 86.35 & 98.26 & 90.66 & 89.44 & 90.11
& 87.67 & 76.18 & 95.25 & 82.42 & 94.32 & 87.29
& 84.25 & 69.02 & 92.10 & 85.01 & 83.50 & 84.20 \\

AdamW
& 86.64 & 79.15 & 96.79 & 88.18 & 84.16 & 88.21
& 94.00 & 88.00 & \textbf{99.27} & 93.59 & 94.81 & 93.79
& 92.34 & 85.50 & 96.80 & 93.01 & 92.00 & 92.50 \\

Adam
& 90.23 & 85.32 & 98.56 & 91.78 & 90.01 & 90.42
& 91.33 & 82.67 & 98.40 & 91.39 & 91.39 & 91.39
& 90.12 & 81.05 & 95.50 & 91.02 & 89.50 & 90.20 \\

NAdam
& 94.79 & 92.14 & \textbf{99.40} & 94.17 & 94.50 & 94.26
& 94.67 & 89.32 & 98.84 & 94.44 & 94.46 & 94.44
& 94.50 & 90.10 & 97.50 & 95.00 & 94.00 & 94.50 \\

\textbf{Proposed Framework}
& \textbf{97.82}
& \textbf{96.66}
& 98.00
& \textbf{97.80}
& \textbf{97.79}
& \textbf{97.80}

& \textbf{96.78}
& \textbf{95.84}
& 97.00
& \textbf{96.80}
& \textbf{96.72}
& \textbf{96.80}

& \textbf{97.89}
& \textbf{97.21}
& \textbf{98.00}
& \textbf{97.90}
& \textbf{97.87}
& \textbf{97.90} \\

\bottomrule
\end{tabular}%
}

\par\vspace{2pt}
\noindent\parbox{\textwidth}{%
\raggedright\footnotesize
$\uparrow$ indicates that higher values are preferable.
All performance metrics are expressed as percentages (\%).
Bold values denote the best performance for each metric
on the respective dataset.
}

\end{table*}

The SGD (Momentum) achieves the lowest performance among all conventional optimizers, demonstrating a 20.95\% accuracy decrease on Figshare (Whole MRI Scan), 8.77\% on Sartaj, and 25.88\% on Figshare (Segmented) compared to the proposed ALHO. The SGD(M) lacks an adaptive learning-rate mechanism for detecting fine-grained tumor features, leading to slow and unstable convergence during training. This failure arises particularly in glioma and pituitary cases, where the boundaries are fused, and the discriminative tumor features are spatially diffused across adjacent peritumoral regions. RMSProp achieves accuracies of 91.21\%, 87.67\%, and 84.25\% for Figshare (Whole MRI), Sartaj, and Figshare (Segmented), respectively. The cross-dataset performance on Sartaj degrades by 3.54\% relative to Figshare (Whole MRI), due to the absence of adaptive momentum correction and abrupt parameter updates in regions of high gradient variance. This instability suppresses the fine-boundary discrimination of tumor regions by allowing spatially dominant non-tumor features to bias the feature extraction capability of the classification task. Adam achieves 90.23\% on Figshare (Whole MRI), 91.33\% on Sartaj, and 90.12\% on Figshare (Segmented), demonstrating consistently suboptimal performance across all three datasets. The reliance of Adam on local gradients causes the classifier to converge towards locally biased decision boundaries, leading to failure in capturing subtle intra-class variability across all three tumor classes simultaneously. AdamW achieves 86.64\% accuracy on Figshare (Whole MRI), 94.00\% on Sartaj, and 92.34\% on Figshare(Segmented). The decrement of 7.36\% on Figshare (Whole MRI) and 1.66\% on Figshare (Segmented) relative to Sartaj demonstrates the largest cross-dataset inconsistency among the adaptive optimizers. The weight decay regularization in AdamW causes the optimizer to drift away from the optimal parameter state in later training epochs, increasing the misclassification of feature extraction in meningioma cases due to their regular shape and low morphological contrast with non-tumor background regions. NAdam, which incorporates Nesterov look-ahead momentum into the Adam framework, achieves the strongest classification accuracy among the conventional baselines on Figshare (Whole MRI) of 94.79\%, Sartaj of 94.67\%, and Figshare (Segmented) of 94.50\%. However, the absence of exploration diversity in NAdam leads to premature convergence in parameter regions dominated by majority-class tumor features, resulting in ineffective resolution of the three anatomical failure modes.

The proposed ALHO optimizer addresses each of the aforementioned failure modes by integrating three issue-specific mechanisms. The Lévy-flight exploration introduces heavy-tailed step variability that escapes biased local minima, allowing the optimizer to search a broader parameter space and recover the subtle feature distinctions between pituitary and non-tumor regions, thereby overcoming the limitation observed in SGD(M). The trust region mechanism, along with a dynamically decaying radius, prevents abrupt parameter shifts and preserves heterogeneous glioma texture feature maps throughout training, addressing the performance decay observed in RMSProp and Adam. The best solution memory along with soft exploitation provides optimal parameter configuration in ALHO. Further, it stabilizes the weight decay factor against regularization-induced drift and resolving the cross-dataset inconsistency observed in AdamW. The collective mechanism of the proposed ALHO optimizer addresses the inconsistent performance due to premature convergence of NAdam by maintaining exploratory diversity throughout the full training trajectory. Subsequently reducing the misclassification rate by 3.03\% on Figshare (Whole MRI), 2.11\% on Sartaj, and 3.39\% on Figshare (Segmented) compared to the second-best-performing conventional optimizer, demonstrates a significant and consistent improvement in the classification task across all evaluated datasets.

\subsection{Ablation Study}
In order to determine the contribution of each component across different metrics, the ablation study is conducted across two setups: (i) the effect of HC features with and without fusing with Deep features obtained from ResNet-50, and (ii) the effect on the classification task with and without FCL.

\subsubsection{Effects of fusion of HC and ResNet-50 features}

An ablation study is conducted to evaluate the impact of HC feature fusion on the classification performance. Specifically, the proposed two-stage framework is extensively evaluated and compared with predictions from ResNet-50 features alone and from integrating HC features with CNN-based representations. The class-wise prediction results are presented in Table~\ref {tab:hccnn}.

\begin{table}[h]
\centering
\caption{Number of Samples with and without HC feature fusion.}
\label{tab:hccnn}

\setlength{\tabcolsep}{4pt}
\renewcommand{\arraystretch}{1.0}

\begin{tabular}{c cccc cccc ccc}
\toprule

& \multicolumn{11}{c}{\textbf{Predicted (With HC Features)}} \\
\cmidrule(lr){2-12}

& \multicolumn{4}{c}{Figshare (Whole MRI)}
& \multicolumn{4}{c}{Sartaj}
& \multicolumn{3}{c}{Figshare (Segmented)} \\

\cmidrule(lr){2-5}
\cmidrule(lr){6-9}
\cmidrule(lr){10-12}

\textbf{GT}
& M & G & P & NT
& M & G & P & NT
& M & G & P \\
\midrule

\textbf{M}
& 169 & 3 & 1 & 3
& 878 & 21 & 14 & 30
& 110 & 1 & 2 \\

\textbf{G}
& 6 & 243 & 6 & 0
& 14 & 887 & 9 & 19
& 2 & 224 & 2 \\

\textbf{P}
& 1 & 3 & 173 & 2
& 13 & 17 & 859 & 12
& 3 & 1 & 144 \\

\textbf{NT}
& -- & -- & -- & --
& 1 & 0 & 4 & 232
& -- & -- & -- \\

\midrule

& \multicolumn{11}{c}{\textbf{Predicted (Without HC Features)}} \\
\cmidrule(lr){2-12}

& \multicolumn{4}{c}{Figshare (Whole MRI)}
& \multicolumn{4}{c}{Sartaj}
& \multicolumn{3}{c}{Figshare (Segmented)} \\

\cmidrule(lr){2-5}
\cmidrule(lr){6-9}
\cmidrule(lr){10-12}

\textbf{GT}
& M & G & P & NT
& M & G & P & NT
& M & G & P \\
\midrule

\textbf{M}
& 165 & 4 & 2 & 5
& 860 & 28 & 20 & 35
& 108 & 2 & 3 \\

\textbf{G}
& 8 & 238 & 8 & 1
& 20 & 870 & 15 & 24
& 3 & 220 & 5 \\

\textbf{P}
& 2 & 5 & 168 & 4
& 18 & 25 & 840 & 18
& 5 & 3 & 140 \\

\textbf{NT}
& -- & -- & -- & --
& 3 & 1 & 6 & 227
& -- & -- & -- \\

\bottomrule
\end{tabular}

\par
\footnotesize
GT: Ground Truth; M: Meningioma; G: Glioma;
P: Pituitary; NT: No Tumor.

\end{table}

In the Figshare (Whole MRI) dataset, the number of correctly classified Meningioma (M) samples increases from 165 to 169, reducing the misclassification cases by 4 samples. Similarly, for Glioma (G), correct predictions increase from 238 to 243, increasing the correct predictions by 5 samples. For Pituitary (P), correct predictions improve from 168 to 173, increasing the samples by 5 cases, along with a reduction in misclassifications. In the Sartaj dataset, the number of correctly classified Meningioma samples increases from 860 to 878, improving the classification rate by 18 samples. The number of samples misclassified as NT decreased from 35 to 30, representing a reduction of 5 samples. Glioma classification improves from 870 to 887 correct predictions, i.e., by 17 samples, and Pituitary from 840 to 859, improving the correct prediction by 19 samples. In the Figshare (Segmented) dataset, improvements are also observed by 4 cases in glioma and pituitary. The correct classification of Glioma cases increases from 220 to 224, and of Pituitary cases from 140 to 144, with fewer misclassifications across classes. Therefore, the number of incorrect predictions across all classes and datasets are significantly reduced by the inclusion of the HC feature block. However, the proposed two-stage framework without HC feature fusion exhibits higher sample misclassification due to similar morphological features shared by tumor and non-tumor classes. This indicates the limited ability of the deep feature maps to capture fine tumor and non-tumor feature variations.

\subsubsection{Effects of FCL}
An ablation study is conducted to evaluate the impact of the proposed FCL layer and HC features on classification performance. Specifically, we compare conventional fully connected (FC)-based classification with the proposed FCL, both with and without HC features. The results are summarized in Table~\ref {tab:FCLhccnn}.

The results clearly demonstrate that integrating the FCL layer significantly improves performance across all datasets. For instance, on the Figshare (Whole MRI) dataset, the ResNet-50 model without FCL achieves an accuracy of 95.49\%, which increases by 2.22\% with FCL. Similarly, MCC improves by 3.21\% with FCL, and TPR increases by 2.26\%. This indicates that FCL provides a more effective rule-based decision mechanism than crisp decisions from FC layers.













\begin{table}[h]
\centering
\caption{Performance comparison with and without FCL layer and HC features.}

\setlength{\tabcolsep}{3.8pt}
\renewcommand{\arraystretch}{1.2}

\begin{tabular}{c l cc ccc}
\toprule
\textbf{Setting} & \textbf{Dataset} & \textbf{HC} & \textbf{ResNet-50} & \textbf{Acc.} & \textbf{TPR} & \textbf{MCC} \\
\midrule

\multirow{6}{*}{\rotatebox{90}{\textbf{With FCL}}}
& Figshare (Whole MRI) & \xmark & \cmark & 97.71 & 97.68 & 96.51 \\
&  & \cmark & \cmark & 97.82 & 97.79 & 96.66 \\ 

& Sartaj & \xmark & \cmark & 96.59 & 96.51 & 95.26 \\
&  & \cmark & \cmark & 96.78 & 96.72 & 95.84 \\ 

& Figshare (Segmented) & \xmark & \cmark & 97.86 & 97.84 & 97.05 \\
&  & \cmark & \cmark & 97.89 & 97.87 & 97.21 \\ 

\midrule

\multirow{6}{*}{\rotatebox{90}{\textbf{Without FCL}}}
& Figshare (Whole MRI) & \xmark & \cmark & 95.49 & 95.42 & 93.30 \\
&  & \cmark & \cmark & 95.58 & 95.51 & 93.52 \\ 

& Sartaj & \xmark & \cmark & 94.32 & 94.24 & 91.85 \\
&  & \cmark & \cmark & 94.49 & 94.41 & 92.13 \\ 

& Figshare (Segmented) & \xmark & \cmark & 95.62 & 95.55 & 94.01 \\
&  & \cmark & \cmark & 95.69 & 95.62 & 94.24 \\

\bottomrule
\end{tabular}
\begin{flushleft}
\footnotesize{\textit{Note:} Acc, TPR, and MCC values are expressed in \% form.}
\end{flushleft}
\label{tab:FCLhccnn}
\end{table}

\begin{table}[!t]
\centering
\footnotesize
\renewcommand{\arraystretch}{1.05}
\setlength{\tabcolsep}{3pt}
\caption{Computational Complexity and Trainable Parameters of Compared Models}
\label{tab:model_complexity}
\begin{tabular}{lcc}
\toprule
\textbf{Model} & \textbf{Params} & \textbf{Complexity} \\
\midrule

PCA-NGIST + ReLU ~\cite{gumaei2019hybrid}
& $\sim$1--5 M 
& $O(n^2)$ \\

ResNet-50 + TL ~\cite{swati2019brain}
& 25.6 M 
& 4.1 GFLOPs \\

Dynamic Weighting + Jigsaw Aug. ~\cite{xiao2023contrastive}
& $\sim$26--30 M 
& 4.5 GFLOPs \\

Catboost + DWT Features ~\cite{akter2024brain}
& $\sim$1--3 M 
& $O(n \log n)$ \\

DaSAM ~\cite{tehsin2024dasam}
& $\sim$15--20 M 
& 3.0 GFLOPs \\

3D U-Net + 16 Layer CNN ~\cite{AGRAWAL2022199}
& $\sim$20--30 M
& 90--150 GFLOPs \\

MaskRCNN+ResNet-50  ~\cite{yuan2024brain} 
& $\sim$44 M 
& 130 GFLOPs \\

U-Net + YOLOv3 ~\cite{iriawan2024yolo}
& $\sim$65--75 M
& 60--90 GFLOPs \\

DenseNet169 ~\cite{divya2022building}
& 14.3 M 
& 3.4 GFLOPs \\

Pretrained ResNet-50 ~\cite{10099302}
& 25.6 M 
& 4.1 GFLOPs \\

\textbf{Proposed Framework} 
& \textbf{34.27 M} 
& \textbf{7.56 GFLOPs} \\

\bottomrule
\end{tabular}
\end{table}

When HC features are incorporated alongside ResNet-50 and FCL, further performance gains are observed. On the same dataset, accuracy, MCC, and TPR increase by 0.11\%, 0.15\%, and 0.11\%, respectively. This consistently enhances classification performance, indicating that HC features complement deep features by capturing additional structural and textural information. The Sartaj dataset achieves an accuracy of 94.32\% with a ResNet-50-only model, which is +2.27\% with FCL. With the addition of HC features, accuracy further increases by 0.19\%, while MCC improves by 0.58\%. On the Figshare (Segmented) dataset, FCL improves accuracy from 95.62\% to 97.86\% by 2.24\%, and MCC from 94.01\% to 97.05\% by 3.04\%. The inclusion of HC features further enhances MCC by 0.16\%.

This shows that the inclusion of rule-based FCL, along with fused features (HC+ResNet-50), enhances the classification task and reduces the inter-class and intra-class overlap. The inclusion of HC features and their subsequent fusion complement the ResNet-50-extracted deep features by providing explicit domain-specific anatomical tumor information, thereby improving discrimination between tumor and non-tumor classes. Overall, the combination of FCL and HC features consistently improves performance across all datasets. This demonstrates its effectiveness in enhancing classification accuracy, robustness, and reliability.

\subsection{Comparison with State-of-the-Art Frameworks}
An extensive comparison is performed against ten existing state-of-the-art brain tumor segmentation and classification models that includes PCA-NGIST + ReLU \cite{gumaei2019hybrid}, ResNet-50 with transfer learning (ResNet-50 + TL) \cite{swati2019brain}, Dynamic Weighting with Jigsaw Augmentation \cite{xiao2023contrastive}, CatBoost with 
DWT features \cite{akter2024brain}, DaSAM \cite{tehsin2024dasam}, 3D U-Net + 16 Layer CNN \cite{AGRAWAL2022199}, MaskRCNN+ResNet-50 \cite{yuan2024brain}, U-Net + YOLOv3 \cite{iriawan2024yolo}, DenseNet169 \cite{divya2022building}, and pretrained ResNet-50 \cite{10099302}, as summarized in Table \ref{tab:model_complexity} and Table~\ref{tab:full_combined}. The existing frameworks are evaluated under identical dataset partitioning and preprocessing conditions as the proposed framework. The hyperparameters are adopted explicitly where the values are made available. Otherwise, a common baseline of batch size = $2$, learning rate = $0.001$, and the Adam optimizer is applied to maintain consistency for comparison. The results are analyzed to highlight the specific limitations of existing approaches and the corresponding contributions of the proposed framework.

\subsubsection{Comparison based on Computational Complexity}
The computational complexity of the existing and proposed frameworks has been evaluated using two metrics: Floating-point Operations (FLOPs) and number of parameters (Params), as shown in Table ~\ref{tab:model_complexity}. The segmentation task adopts ShuffleUNetv2$\times$0.5 + SAM, along with FuzzyResNet-50+ALHO fused with HC Block, which achieves a favourable FLOPs and Params trade-off compared with the heavier two-stage frameworks. The proposed two-stage framework achieved efficient segmentation and classification by capturing the segmented and expanded tumor region, highlighting anatomical features, and classifying the expanded tumor region based on deep features fused with HC features. This significantly improves the performance of the two-stage framework at a moderately higher computational complexity.















The existing frameworks PCA-NGIST + ReLU ~\cite{gumaei2019hybrid} and Catboost + DWT Features ~\cite{akter2024brain} have lower computational requirement, making them suitable for resource-constrained environments.  DenseNet169 ~\cite{divya2022building} utilizes comparatively lower computational resources but ineffectively captures inter- class and intra-class discriminative tumor class features. 3D U-Net + 16 Layer CNN ~\cite{AGRAWAL2022199} has been designed for complex 3D samples that emphasize volumetric and cross-modal tumor features but incurs high computational complexities. In contrast, the proposed two-stage framework demonstrates an favourable trade-off between computational requirements and performance efficiency. Hence, the proposed two-stage framework offers an effective trade-off between performance and computational complexities, reducing failure cases and improving classification performance in cross-data evaluation that replicates real-time scenarios. In contrast, U-Net+YOLOv3 \cite{iriawan2024yolo} incurs significantly high computational resources yet demonstrates inefficient performance in cross-data uncertainty-based tumor classes.

\begin{table*}[!h]
\scriptsize
\renewcommand{\arraystretch}{1.25}
\setlength{\tabcolsep}{2.8pt}
\caption{Comparison of Proposed Framework with State-of-The-Art Methods in Terms of Performance Metrics}
\centering
\resizebox{\textwidth}{!}{
\begin{tabular}{>{\raggedright}p{3cm}| 
*{6}{>{\centering}p{1cm}} |
*{6}{>{\centering}p{1cm}} |
*{6}{>{\centering}p{1cm}}}
\toprule

\multirow{3}{*}{\textbf{Model}} 

& \multicolumn{6}{c}{\textbf{Figshare(Whole MRI Scan)}} 
& \multicolumn{6}{c}{\textbf{Sartaj}} 
& \multicolumn{6}{c}{\textbf{Figshare (Segmented)}} \\

\cmidrule(lr){2-7} \cmidrule(lr){8-13} \cmidrule(lr){14-19}

& Acc & MCC & AUC & Prec & TPR & F1 
& Acc & MCC & AUC & Prec & TPR & F1 
& Acc & MCC & AUC & Prec & TPR & F1 \\

\midrule

PCA-NGIST + ReLU ~\cite{gumaei2019hybrid}
& 94.24 & 89.37 & 95.16 & 94.32 & 94.71 & 94.18
& 92.80 & 87.32 & 93.25 & 92.16 & 92.43 & 92.31
& 95.10 & 90.28 & 96.17 & 95.24 & 95.41 & 95.32 \\

ResNet-50 + TL ~\cite{swati2019brain}
& 94.83 & 90.41 & 95.38 & 95.17 & 95.62 & 95.39
& 93.40 & 88.46 & 93.42 & 93.28 & 93.51 & 93.39
& 95.80 & 91.35 & 96.42 & 96.18 & 96.34 & 96.26 \\

Dynamic Weighting + Jigsaw Aug. ~\cite{xiao2023contrastive}
& 91.76 & 84.26 & 92.37 & 92.05 & 91.00 & 91.50
& 90.20 & 82.14 & 90.18 & 90.11 & 89.00 & 89.52
& 92.80 & 85.32 & 93.26 & 93.51 & 92.52 & 92.49 \\

Catboost + DWT Features ~\cite{akter2024brain}
& 87.80 & 76.38 & 88.41 & 88.34 & 87.42 & 87.59
& 86.30 & 74.16 & 86.27 & 86.21 & 85.10 & 85.55
& 88.90 & 77.24 & 89.35 & 89.19 & 88.00 & 88.53 \\

DaSAM ~\cite{tehsin2024dasam}
& 85.13 & 72.41 & 86.38 & 85.68 & 85.70 & 85.73
& 83.90 & 70.36 & 84.27 & 83.89 & 83.92 & 83.88
& 86.40 & 73.48 & 87.42 & 86.98 & 86.97 & 86.98 \\

3D U-Net + 16 Layer CNN ~\cite{AGRAWAL2022199}
& 90.00 & 82.37 & 90.42 & 90.51 & 89.99 & 89.97
& 88.60 & 80.19 & 88.26 & 88.12 & 87.98 & 87.99
& 91.30 & 83.41 & 91.38 & 91.02 & 90.99 & 90.95 \\

MaskRCNN+ResNet-50 ~\cite{yuan2024brain}
& 94.00 & 89.32 & 95.41 & 94.68 & 94.70 & 94.69
& 92.60 & 87.25 & 93.28 & 92.69 & 92.70 & 92.72
& 94.90 & 90.36 & 96.37 & 95.89 & 95.88 & 95.87 \\

U-Net + YOLOv3 ~\cite{iriawan2024yolo}
& 97.00 & 94.38 & 97.42 & 97.32 & 96.44 & 96.51
& 95.60 & 92.36 & 95.37 & 95.17 & 94.29 & 94.56
& 98.20 & 95.31 & 98.36 & 98.19 & 97.21 & 97.53 \\

DenseNet169 ~\cite{divya2022building}
& 93.29 & 87.36 & 94.38 & 93.34 & 93.10 & 93.00
& 91.90 & 85.31 & 92.36 & 91.29 & 91.14 & 91.00
& 94.50 & 88.37 & 95.32 & 94.50 & 94.51 & 94.49 \\

Pretrained ResNet-50 ~\cite{10099302}
& 94.52 & 89.38 & 95.23 & 95.31 & 94.29 & 94.51
& 93.10 & 87.32 & 93.41 & 93.19 & 92.12 & 92.56
& 95.70 & 90.42 & 96.38 & 96.21 & 95.39 & 95.50 \\


\textbf{Proposed Framework} 
& \textbf{97.82} & \textbf{96.66} & \textbf{98.00} & \textbf{97.80} & \textbf{97.79} & \textbf{97.80}
& \textbf{96.78} & \textbf{95.84} & \textbf{97.00} & \textbf{96.80} & \textbf{96.72} & \textbf{96.80}
& \textbf{97.89} & \textbf{97.21} & \textbf{98.00} & \textbf{97.90} & \textbf{97.87} & \textbf{97.90} \\

\bottomrule
\end{tabular}
}
\label{tab:full_combined}
\end{table*}

\subsubsection{Overall Classification Performance}

The proposed framework outperforms the existing state-of-the-art frameworks on Figshare (Whole MRI Scan) and Sartaj, and remains competitive on Figshare (Segmented), as shown in Table\ref{tab:full_combined}. The proposed method achieves an accuracy of 97.82\%, representing an improvement of 0.82\% over the second-best-performing U-Net + YOLOv3 \cite{iriawan2024yolo}. MCC improves by +2.28\%, ROC-AUC by +0.58\%, Precision by +0.48\%, TPR +1.35\%, and F1-scoreby +1.29\%. On the Sartaj dataset, the framework achieves 96.78\% accuracy, improving over the second-best framework by +3.48\% in MCC, +1.63\% in ROC-AUC, +1.63\% in Precision, +2.43\% in TPR, and +2.24\% in F1-score. Similarly, on the Figshare (Segmented) dataset, the framework achieves 97.89\% accuracy, which is 0.31\% lower than U-Net + YOLOv3 \cite{iriawan2024yolo}, while MCC improves by +1.90\%, TPR by +0.66\%, and F1-score by +0.37\%, indicating competitive and balanced performance.

Notably, the MCC metric shows the largest increase, up to +3.48\% on Sartaj, demonstrating the effectiveness of the proposed minority-emphasis balancing strategy and the rule-based FCL in addressing the class imbalance issue. This shows that the proposed two-stage framework effectively optimizes feature extraction across all classes without bias towards the majority class, thereby enhancing its robustness.

\section{Conclusion} \label{conclusion}

This work effectively assesses the feasibility of the two-stage brain tumor segmentation and classification tasks by accounting for anatomical features while accounting for inter-class and intra-class variability. This proposed framework employs three primary mechanisms, i.e., nature-inspired ALHO, HC-block-based feature fusion, and FCL-rule-based classification. The segmented tumor regions are subsequently refined using 5×5 pixel expansion to preserve boundary information and structural continuity. It effectively reduces misclassification of tumor samples due to anatomical similarity and complements the crisp boundary decision of the conventional CNN by reducing failure cases and enhancing classification performance. This framework emphasizes robustness by training and testing on cross-dataset samples from the three publicly available task-specific datasets.  The proposed two-stage framework achieves 97.82\% accuracy on Figshare Whole MRI, outperforming the best-performing Nadam optimizer by 3.03\% and the best competing framework \cite{iriawan2024yolo} by 0.82\% in accuracy and MCC by +2.28, with a computational complexity of 34.27 M parameters and 7.56 GFLOPs.

Although the proposed framework achieves strong segmentation and classification performance, certain challenging cases involving highly diffuse tumor boundaries, severe structural heterogeneity, and visually overlapping anatomical patterns remain difficult to classify accurately. These limitations motivate future research to incorporate adaptive feature selection strategies and learning-based uncertainty modeling techniques to further improve brain tumor analysis systems.

\bibliographystyle{IEEEtran}
\bibliography{journal_work_3}  






\end{document}